\documentclass[letterpaper, 10 pt, conference]{ieeeconf}
\IEEEoverridecommandlockouts
\usepackage{cite}
\usepackage{microtype}
\microtypesetup{protrusion=false}
\usepackage{amsmath,amssymb,amsfonts}
\usepackage{mathtools}   
\usepackage{algorithmic}
\usepackage{graphicx}
\usepackage{textcomp}
\usepackage[table]{xcolor}
\usepackage{booktabs}
\usepackage{multirow}
\usepackage[nolist]{acronym}
\usepackage[font=small]{caption}
\usepackage{url}
\usepackage[colorlinks=true, urlcolor=blue]{hyperref}

\graphicspath{{figs/}{figs/reuse/}{figs/placeholder/}}

\newcommand{\etal}{\textit{et al}.}

\title{\LARGE \bf DexAnchor: Relation-Space Retargeting for\\
Body-Referenced Geometry on Dexterous Humanoids}

\newif\ifanonymous
\anonymousfalse  

\ifanonymous
    \author{Anonymous Authors%
    \thanks{Author names and affiliations omitted for double-blind review.}%
    }
\else
    \author{Gilbert Tanner$^{1}$, Matthias Heyrman$^{1}$, Mayank Mittal$^{1,2}$, Shengzhi Wang$^{1,3}$, Marco Hutter$^{1}$%
    \thanks{This work has been submitted to the IEEE for possible publication. Copyright may be transferred without notice, after which this version may no longer be accessible.}
    \thanks{$^{1}$ETH Zürich, Switzerland. $^{2}$NVIDIA. $^{3}$The Chinese University of Hong Kong, Hong Kong. Contact: \texttt{gtanne@ethz.ch}}%
    }
\fi

\makeatletter
\providecommand{\bstctlcite}[1]{\@bsphack
  \@for\@citeb:=#1\do{\edef\@citeb{\expandafter\@firstofone\@citeb}%
    \if@filesw\immediate\write\@auxout{\string\citation{\@citeb}}\fi}%
  \@esphack}
\makeatother

\begin{document}
\bstctlcite{BSTcontrol}
\begin{acronym}
\acro{DoF}[DoF]{degree of freedom}
\acroplural{DoF}[DoF]{degrees of freedom}
\acro{DGS}[DGS]{German Sign Language}
\acro{PPO}[PPO]{Proximal Policy Optimization}
\end{acronym}

\maketitle
\thispagestyle{empty}
\pagestyle{empty}

\begin{abstract}
Humanoid motion retargeting often tracks independently mapped body landmarks.
This representation is poorly suited to motions where meaning depends on spatial relationships between body parts rather than on individual landmark positions.
For instance, in sign language, placing a hand at the chin rather than the chest changes the lexical meaning.
We present \emph{DexAnchor}, a video-to-robot system built around a relation-space retargeter that preserves these interactions across embodiments.
The retargeter transfers semantic surface anchors from a parametric human model to the robot's own surface geometry. It then maps distances between anchor pairs so that contact is preserved while larger separations scale with reach.
A sparse whole-trajectory optimization uses these relational targets to generate smooth motions while accounting for joint limits and self-collision.
DexAnchor combines this with fused body and hand reconstruction from monocular video and a gloss-conditioned policy covering $5{,}348$ signs, and we demonstrate execution on a physical humanoid.
Compared to prior baselines, DexAnchor reaches \textbf{77\%} of the labeled body contacts against \textbf{50\%}, with contact error \textbf{41} to \textbf{60\%} lower in every relation class, while matching them on standard whole-body metrics.
We further demonstrate the applicability of the same retargeting formulation to conversational co-speech gestures and two additional humanoid embodiments.
Additional material can be found at: \url{https://leggedrobotics.github.io/dexanchor/}
\end{abstract}

\section{Introduction}
\label{sec:intro}

Transferring human motion from single-camera video to a humanoid requires recovering body pose and fine finger articulation and adapting them to different body proportions and hand kinematics.
During this process, a motion may retain its overall appearance, while losing an intended contact. For instance, a hand meant to touch the chin may instead reach the forehead.
Sign-language motion reproduction provides a demanding case study since finger configuration, hand orientation, and the hands' positions relative to the body and to one another jointly distinguish signs.
Preserving these features requires accurate motion reconstruction and retargeting that accounts for the robot's geometry and kinematic limits.

\begin{figure}[t]
  \centering
  \includegraphics[width=\dimexpr\columnwidth-1pt\relax]{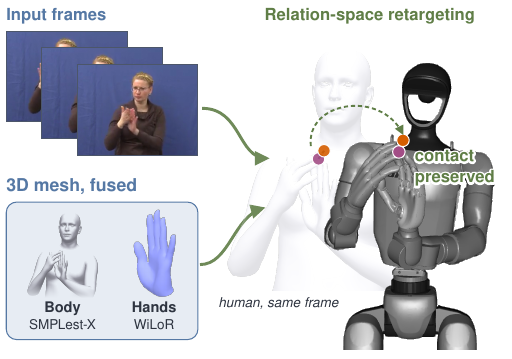}
  \vspace{-15pt}
  \caption{\textbf{Relation-space retargeting.} DexAnchor transfers fused body and hand motion from monocular video to a humanoid, preserving contact and adapting body-relative placement to the robot's geometry.}
  \label{fig:teaser}
\end{figure}

We present a video-to-robot pipeline, \emph{DexAnchor}, that combines fused body and hand reconstruction, motion refinement, and relation-space retargeting (Fig.~\ref{fig:teaser}).
We use the resulting arm--hand motion library to train a reinforcement learning (RL) policy that takes sign labels (\emph{glosses}) as commands and executes the corresponding motions at deployment.

\begin{figure*}[t]
  \centering
  \includegraphics[width=\dimexpr\textwidth-1pt\relax]{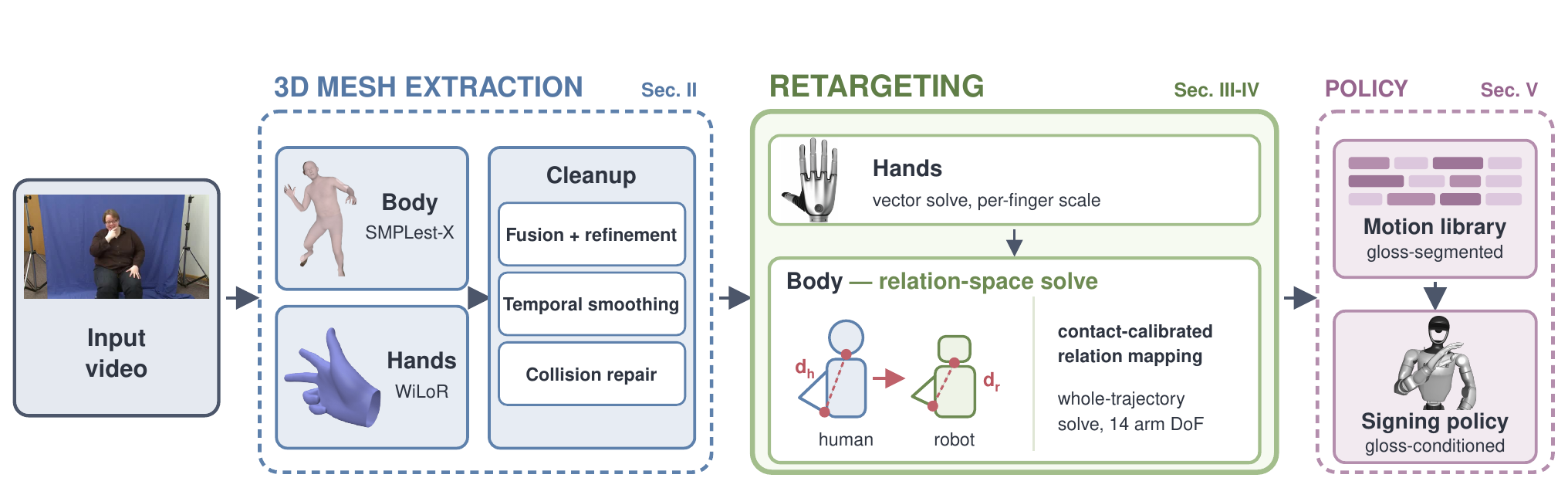}
  \caption{\textbf{DexAnchor system overview.} We fuse and refine body and hand reconstructions from monocular video, then retarget handshapes and body-relative interactions to the robot. The resulting motions are segmented by gloss to train a signing policy that executes gloss commands without reference trajectories at deployment.}
  \label{fig:pipeline}
\end{figure*}

\subsection{Related Work}

\subsubsection{Motion retargeting}

SignBot~\cite{signbot} transfers body joint rotations through aligned T-poses, while GMR~\cite{gmr} optimizes robot poses to match scaled landmark positions and orientations.
Since these methods assign targets to individual body parts, a part may follow its target while missing the body surface it should touch.
Relational methods address this limitation by representing the geometry between points.
Ho~\etal~\cite{ho2010interactionmesh} connect points on interacting bodies through a tetrahedral mesh and minimize their deformation energy during retargeting.
OmniRetarget~\cite{omniretarget} extends this representation to preserve spatial and contact relationships with objects and terrain.
However, these approaches leave the desired separation between body parts implicit in the mesh objective.
We instead map these distances explicitly, preserving contact while scaling larger separations with the robot's reach.

Defining distance targets also requires the corresponding locations on the human and robot surfaces.
Surface-based methods represent contact and proximity through points, or \emph{anchors}, on character meshes~\cite{molla2017egocentric,ye2024meshret,choi2026saig}.
SAIG~\cite{choi2026saig} defines objectives that encourage self-contact and near-body proximity to persist across embodiments.
It trains networks on character datasets to adjust initially defined surface anchors and predict the retargeted motion.
For physical humanoids, our proposed retargeter constructs anchors directly from robot geometry without requiring a learned correspondence model.
We solve for the motion through whole-trajectory optimization with joint-limit and self-collision costs.

\subsubsection{Sign-language motion generation}

Neural Sign Actors~\cite{baltatzis_neural_2024} generates SMPL-X~\cite{smplx} motion through diffusion, SOKE~\cite{soke} generates discrete motion tokens autoregressively, and GLOS~\cite{glos} conditions generation on temporally aligned sign labels.
These systems are often trained on motions reconstructed from recorded videos, making accurate body and hand estimation an important upstream step.
Whole-body regressors such as SMPLest-X~\cite{smplestx} recover a complete human mesh, while dedicated hand estimators such as HaMeR~\cite{hamer} and WiLoR~\cite{wilor} specialize in finger articulation.
Combining their estimates provides a unified representation of body and hand motion.
DexAvatar~\cite{dexavatar} follows this approach and refines the reconstruction through optimization with sign-specific pose priors.
However, its refinement takes nearly two hours for one clip in our benchmark.
This motivates our use of fused estimation with lighter motion refinement to process corpora of thousands of clips.

\subsubsection{Motion imitation}
Executing retargeted motions requires feedback control that accounts for the robot's dynamics.
DeepMimic~\cite{peng_deepmimic_2018} learns such controllers through imitation rewards, using a phase input to indicate progress along the demonstration.
For robot signing, Liang~\etal~\cite{liang_dynamic_2021} represent dual-arm demonstrations using dynamic movement primitives.
SignBot~\cite{signbot} combines a text-conditioned motion generator with a humanoid controller that tracks retargeted sign trajectories.
We instead train a single gloss-conditioned policy directly through RL, using retargeted sign segments as imitation targets.
The policy jointly learns sign execution and transitions between successive gloss commands, without requiring demonstrations of complete gloss sequences.
At deployment, it uses proprioception and current and next gloss commands to execute signs without reference trajectories.

\subsection{Contributions}

In summary, our contributions are:
\begin{itemize}
     \item A monocular reconstruction method combining whole-body and hand estimators with constrained clip-level refinement. It achieves the lowest right-hand error and competitive body error among compared methods on SGNify~\cite{sgnify}, requiring about $90$\,s per clip versus hours for the closest baseline.
     \item A relation-space retargeter using semantic surface anchors to preserve contact and scale larger separations with reach, with trajectory optimization under joint-limit and self-collision costs. For sign language, it recovers $77\%$ of labeled body contacts versus $50\%$ for the strongest baseline, and transfers to co-speech gestures and different humanoids.
    \item A video-to-robot system (Fig.~\ref{fig:pipeline}) using retargeted motions to train a single gloss-conditioned policy for sign execution and transitions. We deploy the full $5{,}348$-sign policy on a physical Unitree~G1 with dexterous hands, driven by gloss commands alone.
\end{itemize}

\section{Motion Extraction}
\label{sec:extraction}

Relation-space retargeting requires human reconstructions that capture fine finger articulation together with each hand's position and orientation relative to the body.
We reconstruct monocular video as a sequence of SMPL-X meshes, a parametric representation of the whole human body.
We first fuse complementary body and hand estimates for each frame, then refine the sequence to improve image alignment, reduce temporal jitter, and correct self-intersections.

\subsection{Fused Body and Hand Reconstruction}

\begin{figure}[t]
  \centering
  \includegraphics[width=\dimexpr\columnwidth-1pt\relax]{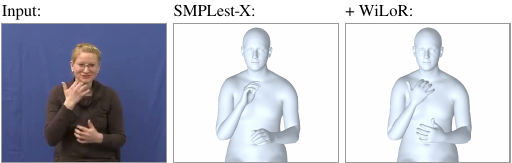}
  \caption{\textbf{Fused body and hand reconstruction.} SMPLest-X captures the overall body pose but misses finger articulation. Incorporating WiLoR hand estimates better preserves the demonstrated handshape.}
  \label{fig:fusion}
  \vspace{-5pt}
\end{figure}

We combine SMPLest-X~\cite{smplestx} for whole-body pose with WiLoR~\cite{wilor} for detailed hand articulation, as shown in Fig.~\ref{fig:fusion}.
WiLoR predicts MANO~\cite{mano} parameters, which we convert to SMPL-X hand poses and integrate with the body reconstruction at the corresponding wrists.
We select these estimators for reliability during hand crossings and occlusions, which are frequent in signing.
On our signing footage, we observed a systematic left-hand positional offset with GVHMR~\cite{gvhmr} and left/right assignment errors in the HaMeR~\cite{hamer} pipeline during hand crossings.
Such errors displace the hands relative to the body or associate their poses with the wrong wrists, compromising the geometry used for retargeting.

\subsection{Refinement and Cleanup}

Framewise reconstruction can leave the arms misaligned with the video and introduce temporal jitter.
We therefore jointly refine the camera parameters $\kappa$, and arm rotations $\Theta=\{\theta_t\}_{t=1}^T$ over the full clip, with $\theta_t^0$ denoting the arm rotations obtained from the initial framewise SMPL-X reconstruction.

To align the reconstruction with the video, we use ViTPose~\cite{vitpose} keypoints $x_{t,j}$ and confidences $c_{t,j}$ for each joint $j$ in frame $t$.
The corresponding SMPL-X joint $J_{t,j}$ projects into the image through $\Pi_\kappa$.
We penalize confidence-weighted reprojection error while regularizing the arm rotations to their initial estimates.
First- and second-order temporal differences, $\Delta\theta_t$ and $\Delta^2\theta_t$, encourage smooth motion.
Following~\cite{akhter2015,dexavatar}, we include an anatomical hinge penalty $\phi(\theta_t)$ that discourages per-joint limit violations, including implausible elbow configurations that can fit the 2D observations.
We minimize the resulting objective with L-BFGS:
\begin{equation*}
\begin{aligned}
&\mathcal{L}(\kappa,\Theta)
= \sum_{t=1}^T \Bigl[
\underbrace{
  w_{\text{2D}} \sum_j c_{t,j}
  \lVert \Pi_\kappa(J_{t,j})-x_{t,j}\rVert^2
}_{\text{data fit based on camera projection}}
\\ &+
\underbrace{
  w_{\text{a}} \lVert \theta_t-\theta_t^0\rVert^2
}_{\text{pose regularization}}
+
\underbrace{
  w_{\text{v}} \lVert \Delta\theta_t\rVert^2
  + w_{\text{t}} \lVert \Delta^2\theta_t\rVert^2
}_{\text{temporal smoothness}}
+
\underbrace{
  w_{\text{b}}~ \phi(\theta_t)
}_{\text{hinge penalty}}
\Bigr].
\end{aligned}
\end{equation*}

After refinement, SmoothNet~\cite{smoothnet} suppresses residual high-frequency jitter.
We then reduce self-intersections using VolumetricSMPL's~\cite{volumetricsmpl} differentiable penetration loss, together with pose anchoring and temporal regularization.
This final step reduces spurious penetrations that would otherwise enter the retargeter as intended body-relative geometry.

Retargeting the processed reference to a robot involves two coupled problems: reproducing the articulated handshapes and placing those hands relative to the body. We address them sequentially, beginning with the hand articulation.

\section{Dexterous Hand Retargeting}
\label{sec:hands}

Handshape and body-relative placement transfer differently across embodiments.
Reproducing a handshape requires mapping fine finger articulation to a many-jointed, under-actuated robot hand, whereas placing the hands requires coordinating the arms and upper body.
We therefore retarget in two stages.
First, we map the human handshape to the robot and fix the resulting finger configuration.
The relation-space stage of Sec.~\ref{sec:relspace} then places the arms and upper body around this realized hand geometry, keeping finger articulation and body-relative placement consistent.

For each hand, we form five wrist-to-fingertip vectors in the wrist frame and retarget them using the \texttt{VectorOptimizer} from dex-retargeting~\cite{dexretarget}. This representation captures handshape independently of the global hand pose, which is determined in the subsequent relation-space stage. We use the vector solver instead of the grasp-oriented \texttt{DexPilotOptimizer}, since its projection of nearby fingertips toward pinch configurations can collapse small but meaningful finger separations.

\paragraph*{Per-finger scaling}
To account for non-uniform human and robot finger proportions, we scale each target vector by the ratio of the corresponding robot and human wrist-to-fingertip reaches.
Unlike the single scale used by SignBot~\cite{signbot}, per-finger scaling prevents an extended finger from curling toward a target placed inside its workspace.
Additionally, we apply a low-pass filter to the resulting joint sequence to suppress frame-to-frame discontinuities.

\begin{figure}[t]
  \centering
  \includegraphics[width=\dimexpr\columnwidth-1pt\relax]{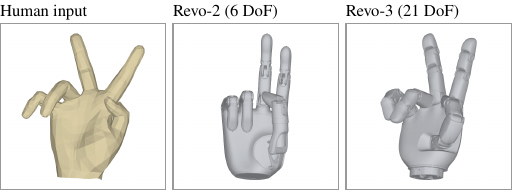}
  \caption{\textbf{Hand kinematics limit handshape fidelity.} Revo-2 lacks finger abduction, leaving index and middle fingers parallel in the `V' handshape. Meanwhile, Revo-3 reproduces the spread.}
  \label{fig:handhw}
\end{figure}

\paragraph*{Embodiment gap}
The fidelity of the resulting handshape remains bounded by the robot's kinematics.
For instance, the BrainCo Revo-2 has one flexion \ac{DoF} per finger but no abduction joint. Consequently, a `V' handshape collapses into parallel index and middle fingers.
The Revo-3 provides independent abduction/adduction for each finger and can reproduce this separation correctly, as shown in Fig.~\ref{fig:handhw}.

\section{Relation-Space Body Retargeting}
\label{sec:relspace}

With the handshape already fixed by Sec.~\ref{sec:hands}, the body retargeter maps the refined SMPL-X sequence to the robot's arm trajectory by matching relative vectors between semantic surface points, using contact-calibrated distances and human body-relative directions.
Independent landmark tracking does not directly constrain these relationships.
For example, for the source landmarks $p_a$ and $p_b$, applying scales $s_a \neq s_b$ generally yields
$s_a p_a - s_b p_b \neq s(p_a - p_b)$,
where $s$ is a common scale.
Thus, even exact tracking of individually scaled targets can produce incorrect inter-point distances, motivating an objective defined directly over these relations.

\subsection{Semantic Surface Anchors}
\label{subsec:anchors}

\begin{figure}[t]
  \centering
  \includegraphics[width=\dimexpr\columnwidth-1pt\relax]{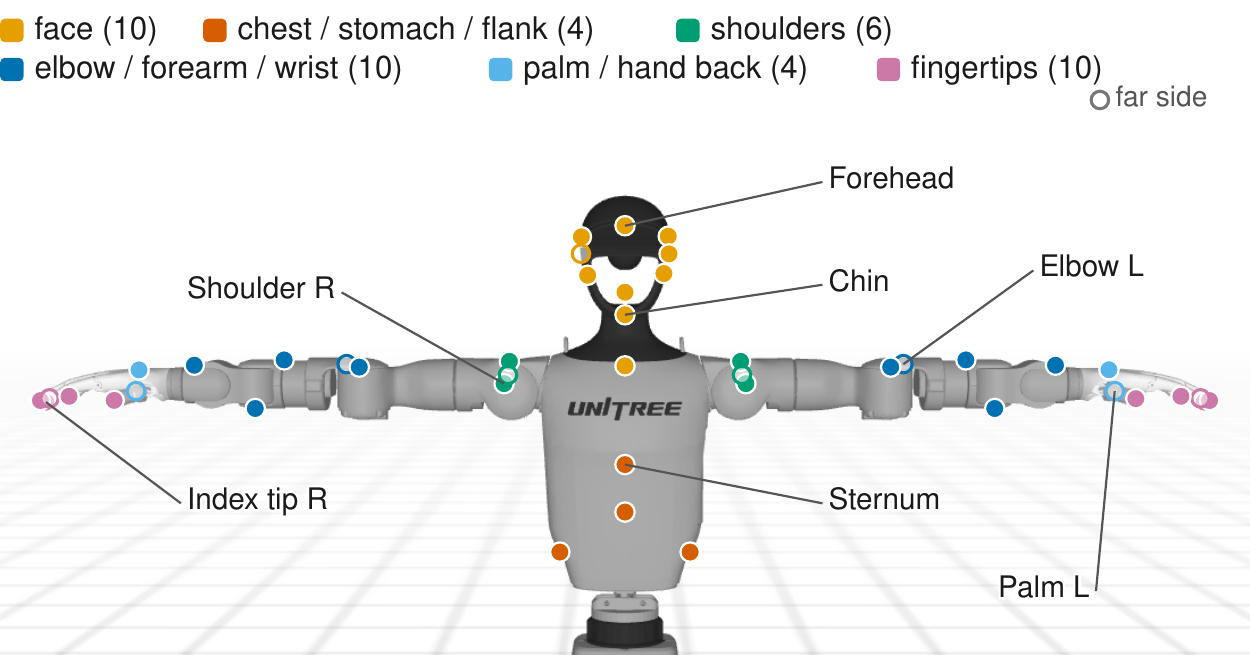}
  \caption{\textbf{Semantic surface anchors on the Unitree~G1.} Anchors define body-relative distance targets for retargeting. Colors indicate anatomical groups; hollow markers denote anchors on the far side.}
  \label{fig:anchors}
  \vspace{-5pt}
\end{figure}

We represent semantic surface points as \emph{anchors}: named locations, such as the chin or sternum, that can serve as motion targets.
On the human, we place anchors on the SMPL-X template mesh.
On the robot, we assign each corresponding location to the link that carries it and project it onto the link's surface.
The resulting points can be adjusted manually in an interactive viewer.
We use $44$ anchors on each embodiment (Fig.~\ref{fig:anchors}), including $24$ distributed across the fingertips, palms, backs of the hands, wrists, forearms, and elbows.
The finger configurations from Sec.~\ref{sec:hands} determine the robot fingertip anchors.
The subsequent retargeting stage only changes their body-relative placement by coordinating the wrists and arms, while preserving the retargeted handshape.

Since we optimize only the arm joints, the distances between the torso anchors remain fixed.
We therefore construct the relation set $E$ from all anchor pairs with at least one endpoint on an arm.
We exclude pairs whose endpoints lie on the same arm, which we treat as near-rigid.
This yields $|E| = 624$ pairs.
We include all of these relations in the objective at every frame, with their relative importance determined by the weights in Sec.~\ref{subsec:mapping}.
Keeping the relation set fixed avoids the objective discontinuities that would arise from activating or deactivating pairs at a distance threshold.

\subsection{Contact-Calibrated Relation Mapping}
\label{subsec:mapping}

Pure scaling alone can turn human contact into a gap on a smaller robot or make a comfortable reach into an unreachable target.
Therefore, for each anchor pair $(i,j) \in E$, we map the distance between the human anchors, $d^H_{ij}$, to a target distance between the corresponding robot anchors, $d^R_{ij}$, as:
\begin{equation}
  d^{R}_{ij} = c_R(i,j) + s_{ij}\,\max\!\left(0,\; d^{H}_{ij} - c_H\right).
  \label{eq:contact-cal}
\end{equation}
The standoff $c_R(i,j)$ specifies the target distance between the robot anchors at contact.
It includes the required self-collision clearance and the depth of each anchor inside its link's collision spheres.
To account for the mesh resolution, human anchor separations up to $c_H = 5$\,mm all map to this standoff.
For larger separations, we scale only the distance beyond $c_H$ by $s_{ij}$ and add it to the standoff.
Following Molla~\etal~\cite{molla2017egocentric}, we compute $s_{ij}$ separately for each anchor pair using the kinematic path connecting them, giving more weight to bones aligned with the relation.

Let $\mathbf{p}^{H}_i$ and $\mathbf{p}^{R}_i$ denote anchor positions on the human and robot in their respective torso frames.
We construct the target vector $\mathbf{t}_{ij}$ by combining the distance $d^{R}_{ij}$ with the direction from human anchor $j$ to anchor $i$.
Applying this direction in the robot torso frame preserves its orientation relative to the body.
The weighted \emph{vector} residual then compares the robot's relative anchor position with this target:
\begin{equation}
    \mathbf{t}_{ij}= d^{R}_{ij}\,
    \frac{\mathbf{p}^{H}_i - \mathbf{p}^{H}_j}
    {\lVert \mathbf{p}^{H}_i - \mathbf{p}^{H}_j \rVert}, \
    r_{ij} = w_{ij}\big[(\mathbf{p}^{R}_i - \mathbf{p}^{R}_j) - \mathbf{t}_{ij}\big],
    \label{eq:relation-residual}
\end{equation}
where $w_{ij}$ controls each relation's contribution to the objective and is computed as described in the following section.

\subsection{Egocentric Weighting}
\label{subsec:weights}

The retargeting objective contains no absolute hand-position tracking term.
Instead, each fingertip's position is determined by its relations to the rest of the body, making the representation egocentric in the sense of Molla~\etal~\cite{molla2017egocentric}.
We control the relative importance of these relations using a distance-adaptive weight:
\begin{equation*}
  w_{ij} = \max \Bigg\{\underbrace{w_{\text{far}}}_{\text{far-field floor}},
    w_{\text{rel}}\Bigg(\frac{d_{\text{ref}}}{d^{H}_{ij}}\Bigg)^{\!2}
     \underbrace{\big[1 + (\beta-1)\,\sigma_{ij}\big]}_{\text{contact boost}}\Bigg\},
  \label{eq:weights}
\end{equation*}
where $w_{\text{far}}$, $w_{\text{rel}}$, $d_{\text{ref}}$ and $\beta$ are hyperparameters.
The inverse-square term gives greater weight to anchor pairs that are close in the human motion.
For example, as a fingertip approaches the chin, its relation to the chin receives more weight than its relation to the far shoulder.
The \emph{contact boost} further emphasizes touch: $\sigma_{ij}$ is a sigmoid of $d^{H}_{ij}$ that approaches one within a touch radius, increasing the proximity-dependent term by up to a factor of $\beta$. This distinguishes contact from nearby hovering. The far-field floor $w_{\text{far}}$ ensures that every relation retains a minimum weight. Thus, even when a hand is far from the body, its fingertip-to-torso relations continue to guide its position relative to the torso.

\subsection{Whole-Trajectory Optimization}
\label{subsec:solve}

We initialize the robot trajectory with an analytic prior.
The root and legs are set to a standing stance, the waist angle is copied from the human spine, and the arms start at the robot's rest pose.
We also define wrist-orientation targets using offsets calibrated once in a T-pose.

Starting from this prior, we optimize all $T$ frames jointly in a single sparse least-squares problem.
The variables are the $14$ arm joint angles $\mathbf{q}_t$ at each frame, and the rest of the body follows the prior. The relation residuals $r_{ij}(\mathbf{q}_t)$ of Eq.~\eqref{eq:relation-residual} carry the body-referenced geometry.
A wrist term compares the robot's wrist orientation $\mathbf{R}_t$ with the calibrated target $\hat{\mathbf{R}}_t$, supplying the hand's global orientation, which the position residuals constrain only weakly.
A rest prior toward the prior pose $\mathbf{q}^{0}_t$ resolves the arm's redundancy, and a hinge $h(\mathbf{q}_t)$ discourages joint-limit violations.
First- and second-order temporal differences $\Delta^{k}\mathbf{q}_t$ encourage smooth motion.
We minimize the resulting objective:
\begin{align*}
  &\min_{\mathbf{q}_{1:T}} \;\sum_{t=1}^{T}\Big[
    \underbrace{\sum_{(i,j)\in E} \lVert r_{ij}(\mathbf{q}_t)\rVert^2}_{\text{relation residuals}}
     + \underbrace{w_{\text{w}}\lVert \mathbf{R}_t - \hat{\mathbf{R}}_t \rVert^2_F}_{\text{wrist orientation}} \\
    &+ \underbrace{w_{\text{r}}\lVert \mathbf{q}_t - \mathbf{q}^{0}_t \rVert^2}_{\text{rest prior}}
     + \underbrace{w_{\ell}\,\lVert h(\mathbf{q}_t) \rVert^2}_{\text{joint-limit hinge}}
     + \underbrace{\sum_{k=1}^{2} w_{k}\lVert \Delta^{k}\mathbf{q}_t\rVert^2}_{\text{temporal smoothness}}\Big].
\end{align*}
We additionally cap how far each arm anchor may move between consecutive frames, at the distance its human counterpart moved after scaling plus a small slack, which rules out the arm-branch flips that the smoothness terms can only discourage.
Expressing the cap in relation space rather than as an actuator velocity limit keeps a fast sign fast and keeps the bound independent of the later slowdown of Sec.~\ref{sec:policy}.

Self-collision is enforced over a sphere decomposition of the robot's collision geometry, with a hard clearance where links would otherwise interpenetrate deeply and a penetration cost on the surfaces a motion is meant to touch. 

\paragraph*{Embodiment Transfer}
\label{subsec:transfer}

\begin{figure}[t]
  \centering
  \includegraphics[width=\dimexpr\columnwidth-1pt\relax]{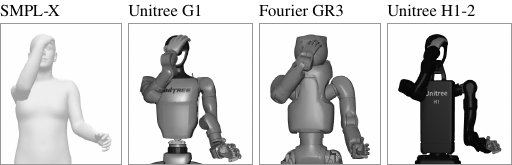}
  \caption{\textbf{Retargeting across humanoid embodiments.} DexAnchor preserves hand placement relative to the face across three humanoids.}
  \label{fig:robot-compare}
\end{figure}

The retargeting objective retains the same form across humanoids; only its geometric instantiation changes.
Semantic anchors preserve their identities but are placed on each robot's surface, while the distance mapping of Eq.~\eqref{eq:contact-cal} adapts to its geometry and scale.
Supporting a new humanoid therefore requires assigning the anchors to its links, calibrating them in a reference T-pose, and constructing a sphere decomposition of its collision geometry.
Fig.~\ref{fig:robot-compare} shows the resulting retargeting across different embodiments.

\section{Gloss-Conditioned Policy}
\label{sec:policy}

The preceding pipeline turns a corpus of human videos into an embodiment-specific dataset of kinematic robot motions.
We next ask how this dataset can be converted into a single policy that executes the motions on hardware.
Sign language provides a particularly structured setting for this problem.
The glosses provide discrete commands, while the motion clips capture the continuous behavior needed to execute them.

We divide each retargeted sentence at its gloss boundaries to form a library of individual signs and, for continuous recordings, their transitions.
Since retargeting enforces geometry and kinematic feasibility but does not model actuator dynamics, we slow the library to match the tracking bandwidth of the Revo-2 fingers.
We train a single motion-imitation policy~\cite{peng_deepmimic_2018}, using reference trajectories only during training and conditioning the actor on the current and next gloss.
Separate arm and hand critics prevent the larger arm return from dominating hand learning.

The actor receives hardware-available proprioception and gloss commands, $
  [\, \tilde{q}_t, a_{t-1}, h_t, e(g_t), e(g_{t+1}), \phi_t \,],
$
where $\tilde{q}_t$ are the joint positions, $a_{t-1}$ is the previous action, and $h_t$ encodes a short proprioceptive history using a 1-D convolution. The fixed embeddings $e(g_t)$ and $e(g_{t+1})$ identify the current and next gloss, while $\phi_t$ encodes progress through the current segment and whether the policy is executing a transition.
The actor outputs a $26$-dimensional arm-and-hand joint position targets.
We exclude joint velocities since Revo-2 reports them with coarse quantization, and causes jitters on hardware.
During training, the critics additionally observes exact simulated velocities and the current reference.

\paragraph*{Gloss conditioning}
A scalable policy requires a compact and stable encoding of each requested sign.
One-hot codes grow with the vocabulary and treat every gloss as unrelated, while we observed that learning embeddings end-to-end through PPO destabilizes the training.
Following GLOS~\cite{glos}, we precompute each gloss with a frozen text encoder~\cite{multilinguale5} and learn only a small projection.
This gives the policy a fixed-dimensional, structured command while allowing PPO to focus on control.

\paragraph*{Rewards}
We follow DeepMimic~\cite{peng_deepmimic_2018} for arm keypoint tracking and regularization, but adapt the objective for fine hand motion. We track finger joints directly because world-frame fingertip errors are dominated by the arm and can hide small changes in handshape. Each tracking term is $r_j = \exp\!\left(-\lVert e_j \rVert / \sigma_j\right) - \lambda_j \lVert e_j \rVert^2$, where $e_j$ stacks its tracking errors, $\sigma_j$ sets the tolerance, and $\lambda_j$ weights the quadratic penalty. The exponential rewards precise tracking, while the quadratic term maintains a learning signal for large errors.

\paragraph*{Transitions}

We augment training with interpolated transitions between sign segments to support gloss orderings absent from the source recordings. Linear interpolation does not generally match the endpoint velocities of the adjoining signs, introducing velocity discontinuities at their boundaries. Instead, we use a quintic Hermite spline that matches position and velocity at both boundaries, yielding a $C^1$-continuous reference. These interpolated trajectories serve as training targets; at deployment, transitions are executed by the actor conditioned on the current and next glosses and phase.
\section{Experiments and Results}
\label{sec:eval}

\begin{table}[tb]
\vspace{5pt}
\caption{Reconstruction error on SGNify (mm). Best and second-best results are bold and underlined, respectively.}
  \label{tab:sgnify}
\rowcolors{3}{gray!15}{white}
\centering
\footnotesize
\setlength{\tabcolsep}{2pt}%
\begin{tabular}{lccc}
\toprule
Method & UBody (-F) $\downarrow$ & Left Hand $\downarrow$ & Right Hand $\downarrow$ \\
\midrule
\rowcolor{white}\multicolumn{4}{l}{\emph{Benchmark protocol}} \\
Neural Sign Actors~\cite{baltatzis_neural_2024} & 46.42 & 16.17 & 15.23 \\
EVA~\cite{eva}             & 40.38 & \underline{13.73} & 13.68 \\
DexAvatar~\cite{dexavatar} & \textbf{30.13} & \textbf{13.53} & \underline{13.08} \\
DexAnchor (ours)             & \underline{38.13} & 17.92 & \textbf{11.75} \\
\midrule
\rowcolor{white}\multicolumn{4}{l}{\emph{Visibility-filtered evaluation}} \\
DexAnchor (ours)             & 33.21 & 11.80 & 11.50 \\
\bottomrule
\end{tabular}
\par\smallskip
  \begin{minipage}{\columnwidth}
    \footnotesize
    Baselines: the three strongest of nine methods evaluated
    by~\cite{dexavatar}. Visibility filtering excludes frames with off-screen vertices and fully occluded hands.
  \end{minipage}
\end{table}

\begin{table*}[t]
  \centering
  \caption{Body retargeting across methods on \acs{DGS} and BEAT2.
    Metrics are grouped by motion properties, body geometry, and feasibility.
    Best and second-best results within each dataset are shown in
    \textbf{bold} and \underline{underlined}, respectively.}
  \label{tab:retarget-main}
  \begin{minipage}[c]{0.235\textwidth}
    \centering
    \begin{tabular}{@{}c@{\hspace{7pt}}c@{}}
      \includegraphics[height=84pt]{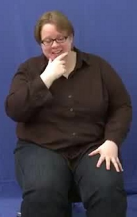} &
      \includegraphics[height=84pt]{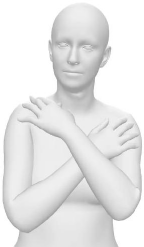} \\[2pt]
      \scriptsize\colorbox{blue!12}{\strut\textbf{\acs{DGS}}} &
      \scriptsize\colorbox{orange!18}{\strut\textbf{BEAT2}} \\
    \end{tabular}
  \end{minipage}\hfill
  \begin{minipage}[c]{0.755\textwidth}
  \centering
  \rowcolors{3}{white}{gray!15}
  \footnotesize
  \setlength{\tabcolsep}{2pt}%
  \renewcommand{\arraystretch}{0.9}%
  \begin{tabular}{@{\extracolsep{\fill}}clcccccccc@{}}
    \toprule
    & \multicolumn{1}{c}{\multirow{2}{*}{Method}} & \multicolumn{2}{c}{Location} & \multicolumn{1}{c}{Orientation} & \multicolumn{2}{c}{Movement} & \multicolumn{2}{c}{Body Geometry} & \multicolumn{1}{c}{Feasibility} \\
    \cmidrule(lr){3-4}\cmidrule(lr){5-5}\cmidrule(lr){6-7}\cmidrule(lr){8-9}\cmidrule(lr){10-10}
    & & Touch (\%) $\uparrow$ & Gap (cm) $\downarrow$ & Palm ($^\circ$) $\downarrow$ & Lag (ms) $\downarrow$ & Step $\downarrow$ & AWD $\downarrow$ & JPE $\downarrow$ & Pen. (mm) $\downarrow$ \\
    \midrule
    \cellcolor{blue!12} & SignBot~\cite{signbot} & 7 & 3.0 & 23.6 & 544 & 0.346 & 5.4 & 5.3 & 35.2 \\
    \cellcolor{blue!12} & GMR~\cite{gmr} & 6 & 17.1 & 43.8 & 762 & 0.378 & 9.1 & 12.7 & 75.3 \\
    \cellcolor{blue!12} & OmniRetarget~\cite{omniretarget} & \underline{50} & \underline{1.1} & \underline{22.8} & \underline{200} & \underline{0.255} & \textbf{3.1} & \underline{4.6} & \underline{8.0} \\
    \cellcolor{blue!12} \multirow{-4}{*}{%
      \rotatebox[origin=c]{90}{%
        \colorbox{blue!12}{\strut\textbf{\acs{DGS}}}%
      }%
    } & {DexAnchor (ours)} & \textbf{77} & \textbf{0.6} & \textbf{18.1} & \textbf{130} & \textbf{0.229} & \textbf{3.1} & \textbf{3.9} & \textbf{6.2} \\
    \midrule
    \cellcolor{orange!18} & SignBot~\cite{signbot} & 12 & 3.0 & 23.8 & 900 & 0.260 & 5.2 & 5.4 & 43.5 \\
    \cellcolor{orange!18} & GMR~\cite{gmr} & \underline{23} & 3.1 & \underline{18.9} & 680 & 0.235 & 4.1 & 5.1 & \underline{9.1} \\
     \cellcolor{orange!18} & OmniRetarget~\cite{omniretarget} & 22 & \underline{2.2} & 19.9 & \underline{460} & \underline{0.218} & \underline{3.7} & \underline{4.8} & \textbf{6.8} \\
    \cellcolor{orange!18} \multirow{-4}{*}{%
      \rotatebox[origin=c]{90}{%
        \colorbox{orange!18}{\strut\textbf{BEAT2}}%
      }%
    } & {DexAnchor (ours)} & \textbf{62} & \textbf{0.7} & \textbf{17.9} & \textbf{413} & \textbf{0.204} & \textbf{3.5} & \textbf{4.0} & 14.6 \\
    \bottomrule
  \end{tabular}
  \end{minipage}
\end{table*}

We evaluate the pipeline from mesh reconstruction and retargeting through policy learning and hardware execution. Our primary dataset is the Public \acs{DGS} Corpus~\cite{dgscorpus}, which provides $\sim50$ hours of \acl{DGS} video, with time-aligned gloss annotations for each hand. To test retargeting beyond signing, we also use BEAT2~\cite{emage}, a co-speech gesture corpus whose provided SMPL-X sequences allow evaluation independently of video reconstruction. Without paired robot ground truth, we compare retargeting methods using geometric proximity labels derived from the shared human source motions, independently of the robot outputs. These labels assess body-relative placement but do not constitute ground-truth physical contact or a measure of linguistic intelligibility.

\subsection{Reconstruction Quality}
\label{subsec:eval-recon}
Table~\ref{tab:sgnify} evaluates reconstruction on the central segments of SGNify~\cite{sgnify}, following DexAvatar, using per-part vertex-to-vertex error after translation alignment.
Our fused reconstruction achieves the lowest right-hand error and the second-lowest upper-body error, behind DexAvatar.
The left-hand score includes frames where the non-dominant hand is outside the image and lacks direct visual evidence.
DexAvatar's learned signing prior may help in these cases; however, our pipeline uses no additional sign-specific prior.
Excluding off-screen vertices and fully occluded hands (bottom row) yields similar errors for both hands: $11.80$\,mm on the left and $11.50$\,mm on the right.

Additionally, SmoothNet~\cite{smoothnet} further improves temporal consistency, reducing jerk by approximately $70\%$ and per-joint velocity error against ground truth by $40\%$.

\begin{figure}[t]
  \centering
  \includegraphics[width=\dimexpr\columnwidth-1pt\relax]{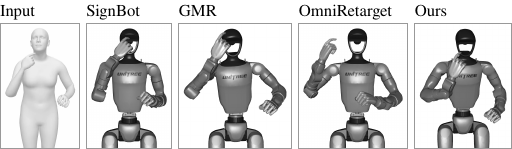}
    \caption{\textbf{Retargeting comparison.} At closest approach, DexAnchor better preserves the intended index-finger--chin relationship.}
  \label{fig:method-compare}
  \vspace{-5pt}
\end{figure}

\subsection{Retargeting Fidelity}
\label{subsec:eval-fidelity}
We test whether explicit body-relative targets help preserve the spatial relationships that organize human motion.
All methods receive the same SMPL-X source motions and retargeted hand configurations, isolating the contribution of body retargeting.
We compare against three approaches: SignBot-style direction matching~\cite{signbot} (reimplemented on our robot), landmark tracking with GMR~\cite{gmr}, and interaction-mesh preservation with OmniRetarget~\cite{omniretarget}.

We evaluate three aspects of signing: \emph{location}, \emph{orientation}, and \emph{movement}.
Handshape is fixed across methods, and we do not evaluate non-manual features.
For \emph{location}, we identify proximity events where human anchor pairs lie within $3$\,cm, then measure the fraction reproduced on the robot and the mean residual distance, accounting for gaps and penetrations.
For \emph{orientation}, we measure palm-normal angular error in corresponding body-relative frames, avoiding differences in world-frame conventions.
For \emph{movement}, we measure the temporal offset between each human proximity event and the robot's closest approach, together with the largest joint displacement between consecutive frames.
Following~\cite{h2hi}, we also report the Average Workspace Distance (AWD), Joint Position Error (JPE), and self-penetration (Pen.).

Table~\ref{tab:retarget-main} reports results on $400$ \acs{DGS} clips sampled over signers, relation classes, and clip lengths, alongside $173$ BEAT2 clips to test retargeting beyond signing.
On \acs{DGS}, DexAnchor reproduces $77\%$ of source proximity events, compared with $50\%$ for OmniRetarget, halves the residual distance, and matches or improves every remaining metric.
The direction- and keypoint-based baselines reproduce few such events. Fig.~\ref{fig:method-compare} illustrates these differences at a chin contact.
On BEAT2, DexAnchor retains its advantage, reproducing $62\%$ of events compared to $23\%$ for the strongest baseline.
Self-penetration remains a limitation on BEAT2 since it increases relative to \acs{DGS} and exceeds OmniRetarget's.

\subsection{Contact Events}
\label{subsec:eval-library}
Metrics over an entire clip can obscure errors during contacts that occupy a few frames.
We therefore extract proximity events from the human motions and group them into four \emph{relation classes}: hand--face, hand--chest, hand--hand, and hand--arm.
We sample $200$ events per class from the dataset and use all four methods to retarget the same short windows.
We measure spatial error at the human's closest approach and timing lag to the robot's closest approach.
This allows evaluation even when the reconstructed surfaces do not reach exact contact.
Table~\ref{tab:retarget-class} shows that DexAnchor achieves the lowest spatial error and the shortest timing lag in every class.
Compared to the strongest baseline in each class, it reduces spatial error by $41$--$60\%$ and timing lag by $32$--$56\%$.
Errors fall below $1$\,cm for chest, hand, and arm relations, while face error decreases from $2.27$ to $1.35$\,cm.

\begin{table}[tb]
  \centering
  \caption{Retargeting fidelity on $200$ proximity events per relation class. Spatial error is measured at the human's closest approach, while timing lag compares human and robot closest-approach times. Best and second-best results are bold and underlined, respectively.}
  \label{tab:retarget-class}
  \rowcolors{4}{gray!15}{white}
  \footnotesize
  \setlength{\tabcolsep}{2.05pt}%
  \begin{tabular}{l cccc cccc}
    \toprule
    & \multicolumn{4}{c}{Error at Closest App. (cm) $\downarrow$}
    & \multicolumn{4}{c}{Timing Lag (ms) $\downarrow$} \\
    \cmidrule(lr){2-5}\cmidrule(lr){6-9}
    Method & Face & Chest & Hand & Arm & Face & Chest & Hand & Arm \\
    \midrule
    SignBot~\cite{signbot}        & \underline{2.27} & 3.22 & 10.35 & 8.34 & \underline{68} & 60 & 162 & 151 \\
    GMR~\cite{gmr}            & 9.79 & 27.18 & 11.48 & 5.51 & 114 & 173 & 130 & 96 \\
    OmniRetarget~\cite{omniretarget}   & 3.56 & \underline{1.77} & \underline{2.22} & \underline{2.32}
                   & 88 & \underline{53} & \underline{68} & \underline{54} \\
    {DexAnchor (ours)}  & \textbf{1.35} & \textbf{0.98} & \textbf{0.94} & \textbf{0.93}
                   & \textbf{30} & \textbf{29} & \textbf{46} & \textbf{32} \\
    \bottomrule
  \end{tabular}
\end{table}

\subsection{Retargeting Ablations}
\label{subsec:eval-ablation}
We next examine which components support these gains through ablations on $213$ contact events (Table~\ref{tab:retarget-ablation}).
Self-collision handling is essential for avoiding pass-throughs: without it, $42\%$ of touches penetrate the target and touch rate falls by $19$ percentage points.
Replacing the analytic prior from Sec.~\ref{subsec:solve} with a keypoint-fit initialization barely changes the touch rate, but roughly doubles the palm error and JPE, and triples the penetration.
We suspect that the solver stays too close to the initial keypoint, which limits changes in the hand pose needed to satisfy the body-relative targets.
Egocentric weighting (Sec.~\ref{subsec:weights}) improves accuracy around contacts.
Removing it slightly improves palm error and JPE, but adds $6$\,mm of penetration and increases the maximum joint step by $50\%$.
Whole-trajectory optimization improves temporal consistency: solving each frame independently offers a small placement gain but increases the maximum joint step by $72\%$.
Finally, removing the wrist-orientation error term (Sec.~\ref{subsec:solve}) increases the touch rate by $5.3$ percentage points and the palm error by $12^\circ$, highlighting the need to preserve orientation along with placement.

\begin{table}[tb]
  \centering
  \caption{Ablation on the $213$ contact events, of which $57$ are touches. The first row is absolute, the rest are signed changes from it. Cells are tinted by the size of the change: red where the variant is worse than the full method, and blue where it is better.}
  \label{tab:retarget-ablation}
  
  \footnotesize
  \setlength{\tabcolsep}{2pt}%
  \renewcommand{\arraystretch}{0.9}%
  \begin{tabular}{lcccccc}
  \toprule
  \multicolumn{1}{c}{\multirow{2}{*}{Variant}}
      & Touch & Gap & Palm & JPE & Pen. & Step \\
      & (\%) $\uparrow$ & (cm) $\downarrow$ & ($^\circ$) $\downarrow$ & (cm) $\downarrow$ & (mm) $\downarrow$ & (rad) $\downarrow$ \\
  \midrule
  Ours & \textbf{68.4} & \textbf{0.84} & \textbf{18.8} & \textbf{3.87} & \textbf{9.0} & \textbf{0.294} \\
  \midrule
  w/o self-collision & \cellcolor{red!15}$-$19.3 & \cellcolor{red!16}+0.26 & \cellcolor{blue!4}$-$0.2 & $-$0.02 & \cellcolor{red!17}+2.9 & \cellcolor{blue!5}$-$0.006 \\
  keypoint-fit initialization & \cellcolor{red!5}$-$1.8 & \cellcolor{red!6}+0.05 & \cellcolor{red!36}+17.7 & \cellcolor{red!36}+4.53 & \cellcolor{red!36}+18.1 & \cellcolor{red!10}+0.044 \\
  w/o egocentric weighting & \cellcolor{red!5}$-$1.8 & 0.00 & \cellcolor{blue!11}$-$3.2 & \cellcolor{blue!5}$-$0.13 & \cellcolor{red!32}+6.2 & \cellcolor{red!25}+0.151 \\
  w/o whole-trajectory opt. & \cellcolor{blue!5}+1.8 & \cellcolor{blue!4}$-$0.01 & 0.0 & +0.01 & \cellcolor{red!7}+0.7 & \cellcolor{red!33}+0.211 \\
  w/o wrist orientation & \cellcolor{blue!7}+5.3 & \cellcolor{blue!11}$-$0.14 & \cellcolor{red!29}+11.7 & \cellcolor{blue!5}$-$0.05 & \cellcolor{blue!6}$-$0.4 & \cellcolor{blue!5}$-$0.006 \\
  \bottomrule
\end{tabular}
\end{table}

\subsection{Handshape Fidelity}
\label{subsec:eval-hands}
To evaluate the hand-retargeting stage of Sec.~\ref{sec:hands},
we compare BrainCo Revo-2 and Revo-3 hands on $400$ diverse human hand poses from $287$ clips.
We scale each human finger to the corresponding robot finger's reach and compare fingertip positions in the wrist frame.
This normalizes finger-length differences and removes global wrist pose from the evaluation.
We report the fingertip error (in mm) at the robot scale in Table~\ref{tab:hand-fidelity}.
The $21$-\acs{DoF} Revo-3 provides a modest overall improvement over the $6$-\acs{DoF} Revo-2, with the largest gains on the most challenging poses.

\begin{table}[t]
  \centering
  \caption{Handshape fidelity measured by fingertip error (mm). Best values are bold, including ties.}
  \label{tab:hand-fidelity}
  \rowcolors{4}{gray!15}{white}
  \footnotesize
  \setlength{\tabcolsep}{2.0pt}%
  \begin{tabular}{lccccccc}
    \toprule
    \multicolumn{1}{c}{\multirow{2}{*}{Hand}}
        & \multicolumn{2}{c}{Overall $\downarrow$}
        & \multicolumn{5}{c}{Per finger $\downarrow$} \\
    \cmidrule(lr){2-3} \cmidrule(lr){4-8}
        & Mean & P90 & Thumb & Index & Middle & Ring & Pinky \\
    \midrule
    Revo-2 (6-\acs{DoF})
      & 7.9 & 14.1
      & 11.0 & 9.0 & \textbf{6.2} & \textbf{5.7} & 7.9 \\
    Revo-3 (21-\acs{DoF})
      & \textbf{6.4} & \textbf{10.4}
      & \textbf{5.9} & \textbf{5.6} & \textbf{6.2} & 6.7
      & \textbf{7.2} \\
    \bottomrule
  \end{tabular}
\end{table}

\subsection{Gloss-Conditioned Policy}
\label{subsec:eval-policy}
Using the retargeted motion library, we test how accurately a single gloss-conditioned policy reproduces arm and hand motion as the vocabulary grows.
At approximately $200$ glosses, one-hot identifiers yield finger-tracking failures in $80\%$ of episodes.
The proposed frozen embeddings of Sec.~\ref{sec:policy} reduce this failure rate to $9\%$.
The conventional L-2 kernel for the tracking reward becomes flat over a part of the error range achieved during training. This provides little reward for reducing the errors further.
Using an exponential kernel over the error magnitude reduces the arm joint tracking error by $46\%$ across $200$ glosses.

Table~\ref{tab:rl} compares policies trained on increasingly large vocabularies, all evaluated on the same $128$-gloss subset.
Fingertip position, palm orientation, and finger joint errors increase with the vocabulary size, while the arm position error remains near $0.042$\,m.
Including recorded sign transitions datasets in training improves every metric (last row), partially recovering the hand accuracy lost as the vocabulary grows.

\begin{table}[tb]
\caption{Policy tracking error as vocabulary size increases.}
\label{tab:rl}
\rowcolors{3}{gray!15}{white}
\centering
\setlength{\tabcolsep}{6pt}%
\begin{tabular}{lccc}
\toprule
\multicolumn{1}{c}{\multirow{2}{*}{\shortstack{Vocabulary\\Size}}}
      & Fingertip & Palm Orientation & Finger Joint \\
      & (m) $\downarrow$ & ($^\circ$) $\downarrow$
      & (rad) $\downarrow$ \\
\midrule
128   & 0.034 & 4.69 & 0.061 \\
256   & 0.037 & 5.35 & 0.067 \\
512   & 0.036 & 6.22 & 0.073 \\
1024  & 0.042 & 7.03 & 0.076 \\
2048  & 0.044 & 7.82 & 0.082 \\
5348  & 0.047 & 8.39 & 0.082 \\
\midrule
5348 + tr.\ & 0.044 & 7.59 & 0.073 \\
\bottomrule
\end{tabular}
\\[2pt]
{\footnotesize \emph{+tr.}: the same vocabulary trained with real inter-sign transitions.}
\end{table}

\begin{figure}[t]
  \centering
  \includegraphics[width=\dimexpr\columnwidth-1pt\relax]{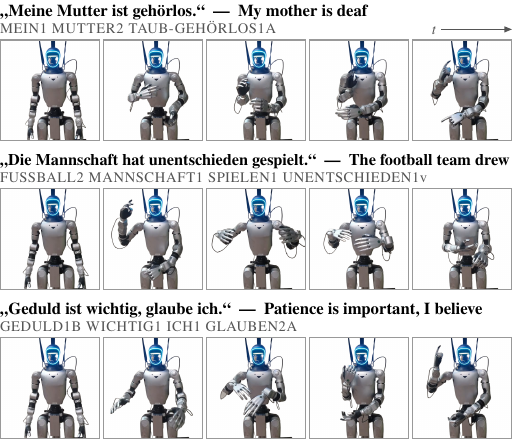}
  \caption{\textbf{Deployment on a physical humanoid.} The speech frontend
  translates a spoken German sentence into glosses, and the policy signs them on a Unitree~G1 with BrainCo Revo-2 hands.}
  \label{fig:hardware}
\end{figure}

\subsection{Hardware Deployment}
\label{subsec:eval-deploy}
We deploy the trained gloss-conditioned policy on a Unitree G1 with Revo-2 hands (Fig.~\ref{fig:hardware}).
At runtime, Whisper~\cite{whisper} transcribes spoken German, and a fine-tuned mBART~\cite{mbart} translates the text into a \acs{DGS} gloss sequence.
The policy executes the signs and their transitions using gloss commands and onboard proprioception.
We combine the upper-body policy with a separate lower-body balancing controller, allowing the robot to sign while standing freely.
In the hardware demonstrations, the robot reproduces the intended body-relative placements, including contacts and near-contacts, without observed unintended self-collisions.
\section{Conclusion}
\label{sec:conclusion}

We presented \emph{DexAnchor}, a video-to-robot system that preserves body-relative interactions through semantic surface anchors, contact-calibrated distance mapping, and whole-trajectory optimization.
On sign-language motions, our proposed retargeter reaches $77\%$ of the labeled body contacts against $50\%$ for the strongest baseline while matching it on standard whole-body metrics.
The same formulation extends to conversational co-speech gesture, reaching $62\%$ of the demonstrated contacts against $23\%$ for the strongest baseline, and transfers to two additional humanoids in simulation.

Additionally, the retargeted sign library supports a gloss-conditioned RL policy that learns sign execution and transitions from segmented demonstrations.
We deploy this policy on a physical Unitree~G1 with dexterous hands, using proprioceptive feedback and current and next gloss commands without reference trajectories at run time. We show that a single policy can cover vocabularies of over $5{,}000$ signs while tracking error grows only gradually, and that a speech frontend drives the robot end to end, from a spoken German sentence to the signed sequence.

\section{Limitations and Future Work}
\label{sec:discussion}

Table~\ref{tab:retarget-main} shows that whole-body pose accuracy and body-referenced contact accuracy capture distinct aspects of the retargeting quality.
Lower pose error does not necessarily imply better contact preservation.
For signing, where hand placement can affect meaning, whole-body metrics should therefore be complemented by measures of relevant body-relative interactions.
Additionally, the current formulation focuses on arm--hand coordination with the waist and lower body fixed, requiring the arms to approximate movements involving torso articulation.
Including waist motion would broaden the range of reproducible gestures.
The geometric relation weights provide a common objective across motions, while weighting relations by their semantic importance could further prioritize the interactions that distinguish particular signs.
Lastly, the hardware deployment demonstrates feasibility within current hardware constraints, although limited hand \acp{DoF} and actuator speeds result in slower signing than human performance.
Integrating facial expression~\cite{shells2026,furhat} remains outside the pipeline, leaving an important component of signing and gesture unrepresented.

\section*{\small ACKNOWLEDGEMENTS}

{\small
We thank the Institute for German Sign Language and Communication of
the Deaf (IDGS) at the University of Hamburg for granting us access
to the Public DGS Corpus~\cite{dgscorpus} for this research. We are
especially grateful to the Deaf signers who contributed their time
and language to the corpus.
\par}

\bibliographystyle{IEEEtran}
\bibliography{references}

\end{document}